\documentclass[10pt,journal,compsoc]{IEEEtran}

\usepackage[utf8]{inputenc}
\usepackage{amsmath,amssymb,graphicx,booktabs}
\usepackage[hidelinks]{hyperref}
\newcommand{\KL}{\operatorname{KL}}
\newcommand{\longgain}{\Delta_{\mathrm{long}}}
\newcommand{\pairgain}{\Delta_{\mathrm{pair}}}
\newcommand{\netgain}{\Delta_{\mathrm{net}}}
\newcommand{\ind}{\mathbf{1}}
\newcommand{\E}{\mathbb{E}}
\title{Marginal-Preserving Latent Coupling for Reconstructing Arousal Trajectories}
\author{Bin~Wen and Xinyu~Li%
\thanks{This work was supported by the Intelligent Cultural Computing Innovation Platform of Lijiang Culture and Tourism College (Project No.~2026sjpt01). \textit{(Corresponding author: Bin Wen.)}}%
\thanks{Bin Wen is with the School of Information, Lijiang Culture and Tourism College, Lijiang, Yunnan 674199, China (e-mail: wenbin@student.usm.my).}%
\thanks{Xinyu Li is with Chengdu University of Information Technology, Chengdu, Sichuan 610225, China (e-mail: 1664077558@qq.com).}}
\date{}
\begin{document}
\IEEEtitleabstractindextext{
\begin{abstract}
Two models can agree on the probability of every adjacent pair of arousal ratings yet disagree on how long a high rating persists. We measure how much these differences matter when reconstructing one observer's missing ratings between two anchors. Our method couples an ordinal decoder's predictions through two latent variables shared across the gap, one for rating level and one for switching propensity. Matrix scaling preserves the distribution at every position. We project the coupled law onto chains that match progressively longer blocks of ratings and compare their probabilities for the recorded paths. For twelve missing ratings in improvised IEMOCAP dialogue, the coupled law reduces joint log loss by 0.340 nats per path relative to the pair-matched chain (95\% interval 0.254--0.429), with gains in all five sessions. In an exploratory analysis, matching every consecutive triple still leaves a gain of 0.182 nats. Exploratory comparisons under the chosen coupling strengths yield larger matched gains for the level-only model in both speech genres and for the switching-only model in K-EmoCon debates. In debates, changes to adjacent probabilities offset most of the gain from longer histories.

\end{abstract}
\begin{IEEEkeywords}
Affective computing, arousal dynamics, conditional random fields, ordinal prediction, sequence completion.
\end{IEEEkeywords}}
\maketitle
\IEEEdisplaynontitleabstractindextext
\IEEEpeerreviewmaketitle

\section{Introduction}
\IEEEPARstart{A}{fter} a speaker has sounded agitated for two consecutive turns, how likely is an observer to rate the next turn as highly aroused? The answer may depend on whether the speaker has just reached that level or has sustained it for several turns. A model can use the entire recording to predict each rating and still treat these two histories identically once the most recent rating is known.

\begin{figure}[!t]
\centering\includegraphics[width=\linewidth]{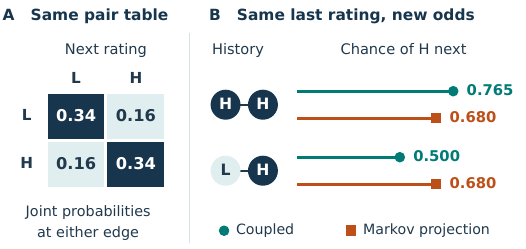}
\caption{Two laws for three ratings. Both have the joint table in A at each edge. In B, the mixture assigns probability $0.26/0.34$ to H after HH and $0.08/0.16$ after LH. Its first-order projection uses $0.34/0.50$ for both. The histories illustrate conditional probabilities within a joint law. During reconstruction the interior ratings are all hidden.}
\label{fig:example}
\end{figure}

Consider a simplified example with two ratings, low (L) and high (H). Half of the gaps have a probability of 0.8 for H at each position, and the other half have a probability of 0.2. Ratings are independent given the type of gap. The marginal probability of H is 0.5, and the probability of two successive H ratings is 0.34. A first-order chain matching both quantities assigns probability 0.68 to H after any history ending in H. The mixture assigns 0.765 after HH and 0.500 after LH (Fig.~\ref{fig:example}). The two histories provide different evidence about the type of gap. Even perfect prediction of the adjacent tables would leave that distinction unresolved.

This distinction matters for affective computing because arousal is often annotated by several observers on a bounded ordinal scale \cite{r1,r2}. Two observers may agree that a speaker sounds agitated and disagree about how long the agitation lasts. Their average can describe a trajectory that neither recorded. We therefore ask for the probability of a complete sequence of judgments from one observer. The inputs are that observer's two endpoint ratings and evidence from the intervening interaction. A model that supplies this distribution can answer questions about the duration or recurrence of a high rating, even when the expected rating at each position is already fixed.

Two kinds of history enter this problem. The sound and movement of a speaker over several turns can inform the rating of the current turn. Within a candidate trajectory, the ratings assigned to earlier turns can change the probability of a later judgment. A decoder can use the entire signal and still give identical next-rating probabilities to any two paths ending at the same level.

We address the two questions in turn. An ordinal conditional random field (CRF) integrates signed evidence about change across the observed gap. Its 35 coefficients are fitted on windows with two missing ratings. We then turn its predictions into a mixture of nine chains. A shared level variable lets earlier high ratings favor continued high ratings. A second variable allows sequences to differ in how often ratings change. Two matrix scalings preserve the decoder's probability at every rating level and position. The construction uses the base chain's probability tables and adds no fitted coefficients.

To measure how much history matters, we project the mixture onto chains that reproduce its probabilities for every contiguous block of a given length. Matching all pairs fixes the expected number of changes. Matching all triples also fixes the probability of three successive high ratings at any given location. Scoring longer trajectories against these projections reveals how much predictive value remains beyond each block size.

In improvised IEMOCAP dialogue, dependence beyond adjacent pairs accounts for 0.340 of the 0.433 nats gained per twelve-rating path. Applying the same parameters to scripted dialogue gives a matched gain of 0.206 and a net gain of 0.259. K-EmoCon debates illustrate why separating the two quantities matters. A gain from retaining longer histories accompanies a deterioration in adjacent probabilities.

\section{Related Work}
\subsection{Whose arousal is being reconstructed?}
Ordinal models use the order of intensity judgments while accommodating nonlinear relationships between expression and rating \cite{r1,r2}. In continuous annotation, observer delay can shift the apparent timing of an event \cite{r3}. Modeling individual annotators also exposes variation that disappears after aggregation \cite{r4}. Collaborative filtering exploits shared structure across raters to recover sparse self-reports \cite{r5}. Our setting uses two ratings from the target observer at inference. We preserve the link between that observer's judgments within the window and share model parameters across windows.

Relative annotation offers a complementary view. RankTrace records perceived changes on an unbounded trace \cite{r6}. Triplet embeddings recover a time-indexed signal from comparisons \cite{r7}, and analyses of continuous annotations document how the annotation procedure affects the resulting trace \cite{r8}. Speech-based estimates of emotion change furnish local directional evidence \cite{r9}. We use such evidence to allocate probability over paths on the original five-level scale. The prediction target is the recorded judgment.

\subsection{Separating marginal forecasts from dependence}
Recurrent imputation, multiresolution refinement, and conditional diffusion address missing observations through different sequence representations \cite{r10,r11,r12}. Attentional copulas separate dependence from marginal models for probabilistic time series \cite{r13,tact2}. For discrete outcomes the joint table matters because the marginal distributions do not determine a unique continuous copula \cite{geenens}. We work directly with positive finite tables, which permits exact evaluation of the mass assigned to each observed sequence.

Marginalized transition models specify marginal means separately from serial dependence \cite{heagerty,lee07}. Marginalized random-effects models extend this principle to repeated ordinal outcomes \cite{lee08}. These models are especially close to our objective. Here an existing decoder supplies a full, input-dependent categorical distribution at every position. We constrain every component average to reproduce those probabilities, then constrain a second model to reproduce the mixture's adjacent tables. The first constraint protects a set of predictions. The second provides a comparison for attributing changes in path score.

\subsection{Path mixtures and short-window supervision}
A latent class shared over a trajectory produces a mixture of Markov chains. Learning the component chains from observed walks is a classical identification problem \cite{gupta}. Our component laws vary with the observed gap. We construct them from an ordinal CRF \cite{r16} by scaling positive matrices to given marginals \cite{csiszar,idel}. The level and switching tilts specify how the components differ. The scaling factors enforce consistency across positions.

Length extrapolation also depends on how positions are represented \cite{r14}. In this task two position rules can agree on every training candidate yet assign very different probabilities to longer sequences. We use one fixed extension for the decoder and apply the same coupling rule at each length. This lets us follow the effects of dependence as the number of missing judgments grows.

\section{An Ordinal Model of a Missing Interval}
\subsection{Inputs and conditional structure}
Let $y_0=a$ and $y_m=b$ denote the observed ratings at the ends of a gap, with $m=g+1$ edges and $g$ missing ratings. We center the scale on $\mathcal Y=\{-2,-1,0,1,2\}$. Let $X$ comprise the anchors and observed signals throughout the gap. We condition all distributions below on $X$ and omit it where convenient. The base law is
\begin{equation}\label{eq:base}
 P(y\mid X)=Z_X^{-1}\exp\left\{\sum_{i=1}^{m} R_i(y_{i-1},y_i;X)\right\}.
\end{equation}
We absorb each interior site score into the edge entering it. Forward--backward inference gives $\mu_t(i)=P(Y_t=i\mid X)$ for every hidden position. Although $R_i$ can depend on every observation, the conditional law of $Y_{t+1}$ given the preceding ratings depends only on $Y_t$ and $X$. This distinction between the range of the inputs and the order of the output law motivates the coupling.

\subsection{Integrating evidence about change}
A classifier assigns probabilities $q_{i,d}$ to downward, unchanged, and upward judgments, $d\in\{-,0,+\}$. With the training prior $\pi_d$, write
\begin{equation}
 r_{i,d}=\log(q_{i,d}/\pi_d),\qquad s_i=(r_{i,+}-r_{i,-})/2.
\end{equation}
The movement contrast $h_i=(r_{i,+}+r_{i,-})/2-r_{i,0}$ expresses evidence for change in either direction. An unavailable edge receives $q_i=\pi$. Define
\begin{equation}\label{eq:integral}
 c_t=\sum_{i=1}^t s_i-\frac{t}{m}\sum_{i=1}^m s_i,\qquad
 U_t=\sqrt{\frac{2m}{3t(m-t)}}\,c_t .
\end{equation}
This standardized cumulative contrast is proportional to the CUSUM statistic used in change-point analysis \cite{r15}. The scale equals one at both training positions. Under independent edge errors of common variance $\sigma^2$, the error variance of $c_t$ is $\sigma^2 t(m-t)/m$, so that of $U_t$ is $2\sigma^2/3$.

There is a useful geometric interpretation. Let $D$ take first differences after padding an interior vector with a zero at each end. The image of $D$ is the zero-sum subspace. Thus $Dc=s-\bar s\mathbf{1}$ is the projection of the edge evidence onto that subspace, where $\mathbf{1}$ here denotes the all-ones vector. The full column rank of $D$ makes $c$ the unique least-squares integral with zero boundary values. A local score $\sum_i s_i(y_i-y_{i-1})$ gives site $t$ the coefficient $s_t-s_{t+1}$. Our added score $\lambda\sum_t y_tU_t$ gives the same site access to an entire rise and fall. For example, the evidence $(1,1,0,0,-1,-1)$ and its negative have identical incident edges at $t=3$, but give $U_3=4/3$ and $-4/3$. This changes the site's odds without increasing the order of \eqref{eq:base}.

\subsection{What short gaps identify}
Let $p$ be the weighted proportion of unchanged edges in the short training windows. We use the following fixed endpoint attenuation and trend statistic, with $u_t=t-(g+1)/2$ and $(v)_+=\max(v,0)$,
\begin{equation}\label{eq:slope}
\begin{split}
 \rho_g&=\frac{3}{3+(g-2)(2p-1)_+},\\
 H_g&=\frac{\rho_g(b-a)}{g+1}\sum_{t=1}^g u_t y_t,\qquad
 H_g^s=\frac{2H_g}{g(g-1)} .
\end{split}
\end{equation}
We fit all 35 coefficients by penalized conditional likelihood over the 25 interior paths at $g=2$. The fitted model uses $H_g^s$. The attenuation uses the three edges of the training window as its reference and activates only when unchanged edges form a majority. Since $\sum_t u_t^2=g(g^2-1)/12$, we have $H_g^s=\rho_g(b-a)\widehat\beta_g/6$, where $\widehat\beta_g$ is the least-squares slope of the interior ratings on position with an intercept. At $g=2$ the two rules coincide on all 25 candidates. Consequently, the training likelihood cannot distinguish their extensions, even though the multipliers differ by a factor of 66 at $g=12$. We keep the slope rule fixed across the base, mixture, and projection. Appendix~\ref{app:base} specifies the 35 coefficients and their estimation.

\section{Marginal-Preserving Latent Coupling}
\subsection{Two variables shared over the gap}
A high rating early in a gap may make later high ratings more likely. Likewise, successive changes may indicate that the observer is switching often between levels. We represent these patterns with independent latent indices $A$ and $B$, drawn once for the entire gap. Each has support $\{1,2,3\}$ with values and probabilities
\begin{equation}
 z=(-\sqrt{3},0,\sqrt{3}),\qquad w=(1/6,2/3,1/6).
\end{equation}
These symmetric nodes have mean zero, variance one and fourth moment three. We sum the nine combinations exactly. $A$ shifts rating levels and $B$ changes the tendency to switch between levels. Each gap receives a fresh pair.

We allocate $\alpha=1-p$ to level and $\beta=p$ to switching. When most edges retain the previous rating, this rule puts greater weight on variation in switching propensity. We chose the rule during development and apply it at every length. Marginal preservation holds for all finite strengths.

\subsection{A common scaling operator}
For a strictly positive matrix $K$ and positive probability margins $r,c$, write $\mathcal S(K;r,c)$ for the solution of
\begin{equation}\label{eq:scale}
 \min_{J\geq 0}\ \sum_{ij}J_{ij}\log\frac{J_{ij}}{K_{ij}}
 \quad\text{subject to}\quad J\mathbf{1}=r,\quad J^\top\mathbf{1}=c.
\end{equation}
Strict convexity and a feasible positive table give a unique solution. The first-order equations yield $J_{ij}=d_iK_{ij}e_j$ for positive vectors $d,e$. We obtain them by alternating row and column scaling \cite{csiszar,idel}. Multiplying the input kernel by positive row or column factors leaves the solution unchanged. Equivalently, scaling preserves all cross-product ratios. This property lets us specify the association within each component independently of its required margins.

\subsection{Splitting the predicted level distributions}
For each site $t$, construct a table over the latent level class $k$ and the centered rating $i$,
\begin{equation}\label{eq:node}
 \begin{split}
 K^{\rm lev}(k,i)&=\exp(\alpha z_k i),\\
 C_t&=\mathcal S(K^{\rm lev};w,\mu_t),\quad
 u_t^k(i)=C_t(k,i)/w_k .
 \end{split}
\end{equation}
The row constraint makes $u_t^k$ a distribution. The column constraint gives $\sum_k w_k u_t^k(i)=\mu_t(i)$. The class ordering is consistent across time. For $k>k'$ and $i>i'$,
\begin{equation}
 \log\frac{u_t^k(i)u_t^{k'}(i')}{u_t^{k'}(i)u_t^k(i')}
     =\alpha(z_k-z_{k'})(i-i').
\end{equation}
A high class shifts weight toward higher ratings in the same likelihood-ratio order at every site, even as the base predictions vary with the conversation. Directly adding a random offset to every site score would generally change those base probabilities after averaging.

\subsection{Coupling successive ratings within a class}
For $t=1,\ldots,g-1$, the potential joining $Y_t$ to $Y_{t+1}$ is $R_{t+1}$ in \eqref{eq:base}. Both anchors have already influenced $\mu_t$. Set
\begin{equation}\label{eq:edge}
\begin{split}
 K_t^\ell(i,j)&=\exp\{R_{t+1}(i,j)+\beta z_\ell\ind\{i\ne j\}\},\\
 J_t^{k\ell}&=\mathcal S(K_t^\ell;u_t^k,u_{t+1}^k),\\
 T_t^{k\ell}(j\mid i)&=J_t^{k\ell}(i,j)/u_t^k(i).
\end{split}
\end{equation}
Changing $\ell$ holds both end distributions of the edge fixed. For distinct $i,j$, the log ratio of the off-diagonal product $J(i,j)J(j,i)$ to the diagonal product $J(i,i)J(j,j)$ changes by $2\beta(z_\ell-z_{\ell'})$ between classes. This gives the second tilt a precise meaning even after scaling.

\textit{Monotonicity of switching.} For fixed $t,k$, let $J_\eta$ solve \eqref{eq:edge} with switching tilt $\eta$, and let $s(J)=\sum_{i\ne j}J(i,j)$. Its objective is $f(J)-\eta s(J)$ for a common strictly convex $f$. Adding the two optimality inequalities at $\eta_2>\eta_1$ yields
\begin{equation}
 (\eta_2-\eta_1)\big[s(J_{\eta_2})-s(J_{\eta_1})\big]\geq 0.
\end{equation}
Equality would require both tables to minimize both objectives, hence coincide. The cross-product ratio above rules this out for positive tables with at least two levels. Thus larger tilts strictly increase the probability of a change at fixed margins.

\subsection{A joint law with the original single-rating forecasts}
The coupled law is
\begin{equation}\label{eq:mix}
 Q(y)=\sum_{k,\ell} w_k w_\ell\, u_1^k(y_1)
 \prod_{t=1}^{g-1} T_t^{k\ell}(y_{t+1}\mid y_t).
\end{equation}
Each term uses the same $(k,\ell)$ at all steps. We evaluate the sum in log space after scoring each complete component path.

\textbf{Proposition 1 (Consistency).} $Q$ has site distributions $\mu_t$ and adjacent tables $\bar J_t=\sum_{k,\ell}w_kw_\ell J_t^{k\ell}$. Setting both tilt strengths to zero recovers $P$ on every path.

\textit{Proof.} The component starts with $u_1^k$. If its current distribution is $u_t^k$, multiplying by its transition gives the joint table $J_t^{k\ell}$. Its column sums yield $u_{t+1}^k$. Induction and averaging establish the marginal claims. With $\alpha=0$, the first scaling gives $C_t=w\mu_t^\top$. With $\beta=0$, the base edge table equals $\exp R_{t+1}$ multiplied by forward and backward factors on its two axes. It has the required margins. Uniqueness in \eqref{eq:scale} therefore restores each base edge table, so every component equals $P$. \hfill$\square$

\textit{What the coupling needs from a decoder.} Let $B_t$ be the base table for $(Y_t,Y_{t+1})$. Replacing $\exp R_{t+1}(i,j)$ in \eqref{eq:edge} by $B_t(i,j)$ leaves every component unchanged. Forward and backward messages multiply the kernel by positive row and column factors. Their log contributions to \eqref{eq:scale} are constant at fixed margins, even after the switching tilt. Thus any positive first-order decoder can supply the required site and pair probabilities without exposing its internal features.

\section{How Much History Does a Path Require?}

\subsection{Matching every adjacent distribution}
From $Q$, define
\begin{equation}\label{eq:proj}
 M(y)=\mu_1(y_1)\prod_{t=1}^{g-1}
 \frac{\bar J_t(y_t,y_{t+1})}{\mu_t(y_t)}.
\end{equation}
The chain $M$ has the same initial law as $Q$ and the same adjacent joint distributions. Averaging the component transition matrices with the original weights would generally fail to give \eqref{eq:proj}. Seeing the current rating already changes the weights of the level classes.

Write $Z=(A,B)$ for the component index. The next-rating law under $Q$ averages component transitions with weights $Q(Z\mid Y_{1:t})$. The projection uses $Q(Z\mid Y_t)$. A single rating updates the level weights but leaves the switching weights at their prior, since $u_t^k$ is independent of $\ell$. A pair of ratings can update both. The gain from retaining history on a path is
\begin{equation}\label{eq:history}
 \log\frac{Q(y)}{M(y)}
 =\sum_{t=2}^{g-1}\log
 \frac{Q(y_{t+1}\mid y_{1:t})}{Q(y_{t+1}\mid y_t)} .
\end{equation}
The histories in this identity factor a joint likelihood. Constructing either distribution requires no revealed interior labels. At $g=2$ the sum is empty, so the two models necessarily coincide. At $g=3$ the first possible difference is precisely the contrast in Fig.~\ref{fig:example}.

\subsection{A local signature of longer memory}
For a fixed current rating $j$ at site $t$, consider the event that both neighboring ratings exceed a threshold $c$. In a first-order chain the two neighbors are conditionally independent given $j$. The component tables determine how far the mixture departs from independence.

\textbf{Proposition 2 (Three-rating contrast).} For $1<t<g$, let $\nu_{k\ell}=w_kw_\ell u_t^k(j)/\mu_t(j)$ and define the two component probabilities
\begin{equation}
 L_{k\ell}=\frac{\sum_{i>c} J_{t-1}^{k\ell}(i,j)}{u_t^k(j)},
 \quad
 V_{k\ell}=\frac{\sum_{i>c} J_t^{k\ell}(j,i)}{u_t^k(j)} .
\end{equation}
For $E=\{Y_{t-1}>c,Y_{t+1}>c\}$, the difference is
\begin{equation}\label{eq:triple}
 Q(E\mid Y_t=j)-M(E\mid Y_t=j)=
 \operatorname{Cov}_{\nu}(L,V).
\end{equation}
\textit{Proof.} Bayes' rule gives $\nu$ as the posterior distribution of the two indices given $Y_t=j$. Within a component the two neighbors are conditionally independent, so the first probability is $\sum_{k,\ell}\nu_{k\ell}L_{k\ell}V_{k\ell}$. Matching the two adjacent tables fixes the two conditional means. The Markov property of $M$ makes its probability the product of these means. Subtraction gives \eqref{eq:triple}. \hfill$\square$

When $j>c$, the contrast measures how much probability the mixture adds to three successive high ratings, conditional on a high center of level $j$. In Fig.~\ref{fig:example}, given a high center, the posterior weights of the high and low classes are 0.8 and 0.2. The two neighboring probabilities coincide within a class. Their posterior covariance is $0.8\cdot0.2\cdot(0.8-0.2)^2=0.0576$. Multiplying by 0.5 for the center gives the difference $0.2600-0.2312$ in the probability of HHH. The identity also gives a boundary case. When the component index changes only one of the two conditional expectations, this particular three-rating contrast vanishes.

\subsection{Matching successively longer blocks}
For a history length $r$ between 1 and $g-1$, define
\begin{equation}\label{eq:order}
 M_r(y)=Q(y_{1:r})\prod_{t=r}^{g-1}Q(y_{t+1}\mid y_{t-r+1:t}).
\end{equation}
The endpoints of this family are $M_1=M$ and $M_{g-1}=Q$. All conditionals use the same observed input $X$. For example, $M_2$ reproduces every three-rating probability in Proposition 2. Any remaining difference in path score depends on information beyond that comparison.

\textbf{Proposition 3 (Matched histories).} $M_r$ matches all consecutive blocks of $r+1$ ratings under $Q$. For any positive chain $H$ of order at most $r$ conditional on $X$,
\begin{equation}\label{eq:kl}
 \KL(Q\|H)=\KL(Q\|M_r)+\KL(M_r\|H).
\end{equation}
Thus $M_r$ uniquely minimizes the forward divergence in this family. For $r<g-1$ the reduction in model divergence from retaining one more rating is
\begin{equation}\label{eq:cmi}
\begin{split}
 &\KL(Q\|M_r)-\KL(Q\|M_{r+1})\\
 &\quad=\sum_{t=r+1}^{g-1} I_Q(Y_{t+1};Y_{t-r}\mid Y_{t-r+1:t}).
\end{split}
\end{equation}

\textit{Proof.} The first $r$ ratings have law $Q$. Multiplying a matching $r$-block by the conditional in \eqref{eq:order} gives a matching $(r+1)$-block. Summing out its first rating proves the induction step. The log ratio $\log(M_r/H)$ is a sum of functions of these blocks and the initial segment. Its expectation agrees under $Q$ and $M_r$, giving \eqref{eq:kl} by splitting $\log(Q/H)$. Uniqueness follows from nonnegativity and the equality condition for KL divergence. Finally, $M_{r+1}$ and $M_r$ agree on the initial $r+1$ ratings. The expected log ratio of their remaining conditionals under $Q$ gives \eqref{eq:cmi} by the definition of conditional mutual information \cite{r17,r18}. \hfill$\square$

The model divergence is nonincreasing in history length. Whether the recorded paths benefit depends on their law $P_*$,
\begin{equation}\label{eq:risk}
 \E_{P_*}\log\frac{Q(Y)}{M_r(Y)}
 =\KL(P_*\|M_r)-\KL(P_*\|Q).
\end{equation}
This difference can have either sign. We estimate it by scoring the same withheld paths at every order.

\subsection{Separating two changes to the base law}
Let $L(H)$ denote average negative log probability of the observed paths under $H$. Our primary quantity is $\longgain$. We also measure the net gain and the change attributable to moving between the two first-order laws,
\begin{equation}\label{eq:breakdown}
\begin{split}
 \longgain &= L(M)-L(Q),\quad \pairgain=L(P)-L(M),\\
 \netgain &=L(P)-L(Q)=\pairgain+\longgain.
\end{split}
\end{equation}
The equality holds path by path and under any common evaluation weights. Positive values denote reductions in loss. All three laws assign the same probabilities at each position. Only $Q$ and $M$ also match every adjacent table. This distinction matters whenever the two terms have opposite signs.

\subsection{Computational cost}
For $d$ rating levels and $K$ classes per variable, the base pass costs $O(gd^2)$ and $s$ scaling sweeps cost $O(sgK^2d^2)$. Once transitions are available, scoring a path under $Q$ costs $O(gK^2)$. For the full projection profile we start at each site, propagate all $K^2$ component masses along the scored path and store each contiguous block probability. Ratios of these probabilities give \eqref{eq:order} for all orders in $O(g^2K^2)$ time. At $g=12$ this requires 78 block probabilities per scored path, even though the space contains $5^{12}=244{,}140{,}625$ paths.
\section{Experimental design}
\subsection{Recovering a single observer's path}
Table~\ref{tab:coverage} summarizes the four evaluation sets. We mask the interior of an annotated sequence, retain its endpoints, and score the withheld ratings. Within a speaker or participant stream, windows contain $g+2$ observations and advance by $g+1$ positions. Consecutive windows may share one anchor. A path is eligible when the same annotator covers every position. Multiple observers of a segment yield distinct paths. Window selection includes constant paths and uses no interior change criterion.

\begin{table}[!htbp]\centering\footnotesize
\caption{Eligible single-observer paths. The speech rows are IEMOCAP. Group counts refer to $g=12$.}\label{tab:coverage}\smallskip
\setlength{\tabcolsep}{2.25pt}\resizebox{\columnwidth}{!}{\begin{tabular}{@{}lrrrrr@{}}\toprule
\textbf{Set} & \textbf{g = 2} & \textbf{g = 4} & \textbf{g = 8} & \textbf{g = 12} & \textbf{Groups} \\
\midrule
Improvised & 1543 & 925 & 471 & 302 & 5 sessions \\
Scripted & 1762 & 1032 & 532 & 356 & 5 sessions \\
EmoWOZ-CS & 2507 & 991 & 167 & 44 & 25 participants \\
K-EmoCon & 6765 & 4035 & 2210 & 1520 & 16 debates \\
\bottomrule\end{tabular}}\end{table}
\textbf{Secondary use and informed consent.} We analyzed existing records from \href{https://sail.usc.edu/iemocap/release_form.php}{IEMOCAP}, \href{https://lt3.ugent.be/resources/emowoz-cs-en-nl}{EmoWOZ-CS} and \href{https://zenodo.org/records/3762962}{K-EmoCon}. We recruited no participants, collected no new recordings and did not seek new consent for this secondary analysis. The original studies governed participant consent. The linked providers control access to the source data. We share aggregate results in the supplement, without participant records.

\textbf{IEMOCAP \cite{r19}.} Within a dialogue we follow successive turns of the same speaker and retain raters common to the dialogue. Each of five folds holds out a complete session. The other four sessions supply improvised training material. At training length we require all three edges to be valid. Longer windows retain incomplete edges with neutral evidence. Both genres of the held-out session are evaluated with the same fitted model. At twelve missing ratings, 143 improvised and 164 scripted segments contribute paths from 77 and 70 dialogues, respectively.

\textbf{EmoWOZ-CS \cite{r20}.} We use the original Dutch customer messages in dialogue order, retaining the external arousal annotations linked by annotator. We group the customer's conversations together in a five-fold participant split. Eligibility narrows from 178 participants at two positions to 25 at twelve, where 38 segments remain.

\textbf{K-EmoCon \cite{r21}.} Five external rating streams for each of 32 participants are aligned on the common five-second grid. We hold out both participants in one debate at a time. We align the five streams at their ends, take their common suffix, and keep as many initial windows of this suffix as fit within the debate duration. Each of the 16 debates contributes to evaluation at every length. A gap of twelve here hides one minute of ratings. In the dialogue corpora a gap counts turns and has variable duration.

\begin{table*}[!t]
\centering\small
\caption{Joint log loss and paired gains at twelve missing ratings (nats per path). The projection matches every adjacent table of the coupled law. Brackets give nominal 95\% paired bootstrap intervals across all folds, including development folds. Differences use unrounded values.}\label{tab:main}
\setlength{\tabcolsep}{3.3pt}
\begin{tabular*}{\textwidth}{@{\extracolsep{\fill}}lrrrccc@{}}
\toprule
& \multicolumn{3}{c}{Joint NLL} & \multicolumn{3}{c}{Reduction in joint NLL} \\
\cmidrule(lr){2-4}\cmidrule(l){5-7}
Setting & Base $P$ & Projection $M$ & Coupled $Q$ & $\pairgain$ & $\longgain$ & $\netgain$\\
\midrule
Improvised & 11.764 & 11.671 & 11.331 & $0.093\;[0.050,0.140]$ & $0.340\;[0.254,0.429]$ & $0.433\;[0.319,0.555]$ \\
Scripted & 12.189 & 12.136 & 11.930 & $0.053\;[0.017,0.088]$ & $0.206\;[0.142,0.275]$ & $0.259\;[0.180,0.345]$ \\
EmoWOZ-CS & 6.774 & 6.734 & 6.576 & $0.040\;[-0.021,0.124]$ & $0.158\;[0.008,0.390]$ & $0.198\;[0.005,0.501]$ \\
K-EmoCon & 3.154 & 3.201 & 3.142 & $-0.047\;[-0.079,-0.010]$ & $0.059\;[0.035,0.088]$ & $0.012\;[-0.034,0.074]$ \\
\bottomrule
\end{tabular*}
\end{table*}
\begin{figure*}[!t]
\centering\includegraphics[width=.975\textwidth]{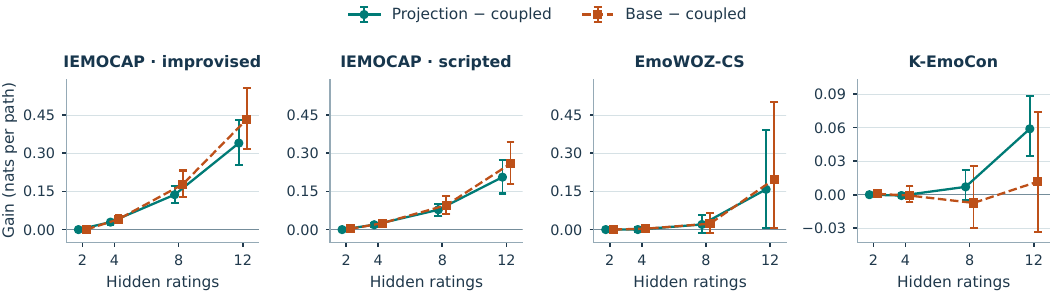}
\caption{Gains over the matched projection and the base decoder, with paired 95\% intervals. At two missing ratings the projection is the entire joint distribution. Estimates at the same length are offset for legibility. The debate panel uses a finer vertical scale.}
\label{fig:length}
\end{figure*}
\subsection{Information supplied to the decoders}
We train each corpus separately. The edge estimators use text, speech and video for IEMOCAP, paired customer messages for EmoWOZ-CS, and wrist signals for K-EmoCon. All decoders receive the same anchors, edge probabilities and training priors within each comparison. We cross-fit edge predictions by group inside the training split and estimate all parameters and counts there (Appendix~\ref{app:details}).

\textbf{Linear CRF.} Each of the 25 transitions receives a bias, three log likelihood ratios and an edge validity flag. Each of five candidate levels receives separate five-category indicators for the two anchors. One further coefficient weights the log transition prior. This gives $25\times5+5\times10+1=176$ coefficients.

\textbf{BiGRU-CRF.} A bidirectional gated recurrent unit reads the sequence and supplies site scores to a linear-chain CRF. Edge features also predict a full transition matrix. This comparator can learn a long-range function of the observations directly. We average path probabilities across three training seeds.

\textbf{Window bridge.} We also construct a longer path from overlapping distributions trained on two missing ratings. The score begins with the log probability under the first-order transition prior. Each four-rating window adds the log ratio of its 17-feature log-linear conditional probability to the corresponding prior bridge, given its candidate endpoints. A factor $(g+1)/(3(g-1))$ adjusts for average edge multiplicity. An order-three recursion normalizes the resulting score over full paths.

\textbf{Supervision.} The main path decoders learn from $g=2$ windows. The upstream classifier uses eligible adjacent pairs throughout training dialogues. In a separate comparison we train a BiGRU-CRF directly on eight missing ratings in IEMOCAP. Each system receives the same observed information for a given test gap.
\subsection{Comparisons and study design}
We use the same trained CRF to obtain the base law $P$, the coupled law $Q$, and, through $Q$, the matched chain $M$. The primary comparison is $\longgain$ on improvised IEMOCAP at $g=12$. It holds all adjacent distributions fixed. We report $\netgain$ alongside it to show the end-to-end effect.

We study the two factors by retaining just the level tilt $(\alpha,0)$ or switching tilt $(0,\beta)$. Each variant has its own matched projection. To assess the base decoder, we remove the integrated field and refit the other 34 coefficients, or suppress $H_g^s$ at $g>2$.

We compared perturbing potentials, mixing normalized chains and constrained coupling on folds 1--2 of each corpus. With the rule fixed, we examined fold 3 in IEMOCAP and EmoWOZ-CS and folds 3--4 in K-EmoCon. The pilot prioritized net gain and recorded the matched gain. Before the full run we designated the matched gain at twelve ratings in improvised speech as primary. Full estimates include development folds. We report the later folds separately to assess stability within each corpus. They share training groups with the earlier folds. Higher-order and single-factor projections are exploratory analyses of the frozen models.

\subsection{Scores and uncertainty}
We score each path by joint negative log likelihood (NLL) in nats. For marginal cumulative distributions $G_t$, the normalized ranked probability score (RPS) is \cite{r22,r23}
\begin{equation}
 \mathrm{RPS}=\frac{1}{4g}\sum_{t=1}^g\sum_{j=-2}^{1}
 \big(G_t(j)-\ind\{y_t\le j\}\big)^2 .
\end{equation}
Both losses favor lower values. RPS checks marginal preservation in our main comparison and measures the effect of changing the base decoder in the earlier comparison.

We weight units equally within each parent group. The levels are session, dialogue and path for IEMOCAP, participant, dialogue and path for EmoWOZ-CS, and debate, participant and path for K-EmoCon. We compute paired percentile intervals using 10,000 resamples of dialogues within fixed sessions, participants or debates, respectively. We keep the nested weights and reuse draws across models. The intervals condition on the fitted models and selected rule. Secondary intervals are pointwise. Different lengths reuse conversations and have different eligibility sets.

\section{Results}
\subsection{The value of rating history}
At twelve missing ratings in improvised IEMOCAP dialogue, the coupled law reduces joint log loss by 0.433 nats per path over the base (Table~\ref{tab:main}). Changes in adjacent probabilities account for 0.093. Retaining history beyond the last rating accounts for 0.340 [0.254, 0.429], or 78.4\% of the net reduction. Relative to the matched chain, the weighted geometric mean probability ratio for the recorded paths is 1.405.

\begin{figure}[!t]
\centering\includegraphics[width=.96\linewidth]{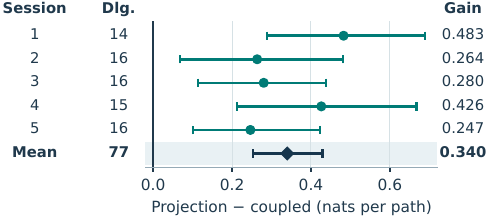}
\caption{Gain over the matched projection for improvised speech at $g=12$. Each row gives the number of dialogues, the paired mean, and its interval. The last row weights sessions equally.}
\label{fig:sessions}
\end{figure}

The matched gain ranges from 0.247 to 0.483 across the five sessions (Fig.~\ref{fig:sessions}). Leaving out one session at a time gives means of 0.304 to 0.363. In the two sessions added during the full run, the matched gain is 0.336 [0.208, 0.490] across 31 dialogues and the net gain is 0.434.

\subsection{Transfer across lengths and genres}
In both IEMOCAP genres the coupled law improves on its projection and on the base in every session at all three extrapolation lengths (Fig.~\ref{fig:length}). In improvised speech the matched gain rises from 0.029 to 0.137 to 0.340 nats per path at four, eight and twelve positions. Per hidden rating the gains are 0.0073, 0.0171 and 0.0283 nats. Across all four lengths, the coupled model's loss per rating ranges from 0.944 to 0.961 in improvised speech and from 0.988 to 0.999 in scripted speech. Eligibility varies with length.

Using the same parameters, we obtain matched gains of 0.019, 0.078 and 0.206 nats in scripted dialogue. At twelve positions the net gain is 0.259. The two additional sessions give a matched gain of 0.183 [0.078, 0.311]. In Dutch customer dialogue the exploratory estimate reaches 0.158 [0.008, 0.390] at twelve positions, with gains for 14 of 25 participants across 44 paths.

\begin{figure*}[!t]
\centering\includegraphics[width=.975\textwidth]{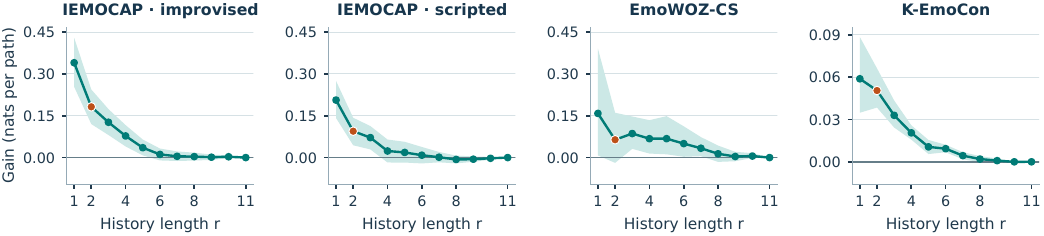}
\caption{How much predictive gain remains after matching longer blocks? Each panel holds the twelve-rating paths and the coupled law fixed. The curve gives $L(M_r)-L(Q)$, with pointwise 95\% intervals. Orange marks the projection matching all triples. At $r=11$ the two laws coincide. The debate panel has a finer scale.}
\label{fig:history}
\end{figure*}

\subsection{Beyond three consecutive ratings}
Does the three-rating pattern in Fig.~\ref{fig:example} explain the entire gain? We vary the history length on the same twelve-rating paths (Fig.~\ref{fig:history}). For improvised dialogue, moving from $M_1$ to $M_2$ recovers 0.158 [0.117, 0.200] nats per path. The remaining 0.182 [0.120, 0.244] favors $Q$ even though $M_2$ reproduces every consecutive triple, including the conditional contrasts in Proposition 2. In the two additional sessions this difference is 0.167 [0.068, 0.275].

Matching every five-rating block leaves 0.077 [0.040, 0.116] nats in improvised speech. Matching seven leaves 0.011 [$-0.010$, 0.032]. The gain after matching triples is 0.095 [0.044, 0.143] in scripted speech, 0.064 [$-0.019$, 0.161] in Dutch dialogue and 0.051 [0.038, 0.066] in debates. These curves measure the history used by the fitted law on the observed paths.

\subsection{Offsetting effects in debates}
In K-EmoCon, $Q$ improves on $M$ in 14 of 16 debates. Moving from $P$ to $M$ raises loss in 14 debates. The matched gain of 0.059 and the adjacent loss of 0.047 leave a net gain of 0.012 [$-0.034$, 0.074], positive in five debates. Across the twelve debates added in the full run, the matched gain is 0.044 [0.024, 0.066] and the net change is $-0.026$ [$-0.051$, 0.008].

\begin{table}[!t]
\centering\footnotesize
\caption{Exploratory gains over each variant's own pair-matched projection at twelve ratings (nats per path). Brackets give pointwise 95\% paired intervals.}\label{tab:ablation}
\setlength{\tabcolsep}{1pt}\renewcommand{\arraystretch}{1.5}
\begin{tabular*}{\columnwidth}{@{\extracolsep{\fill}}lrrr@{}}
\toprule
Setting & Level only & Switch only & Both\\
\midrule
Improvised & \shortstack[r]{0.30183\\{}$[0.221,0.385]$} & \shortstack[r]{0.09513\\{}$[0.047,0.148]$} & \shortstack[r]{0.34000\\{}$[0.254,0.429]$} \\
Scripted & \shortstack[r]{0.20354\\{}$[0.142,0.267]$} & \shortstack[r]{0.02997\\{}$[-0.001,0.063]$} & \shortstack[r]{0.20620\\{}$[0.142,0.275]$} \\
EmoWOZ-CS & \shortstack[r]{0.08924\\{}$[0.013,0.206]$} & \shortstack[r]{0.12458\\{}$[-0.015,0.336]$} & \shortstack[r]{0.15831\\{}$[0.008,0.390]$} \\
K-EmoCon & \shortstack[r]{0.00018\\{}$[0.0001,0.0004]$} & \shortstack[r]{0.05887\\{}$[0.0348,0.0884]$} & \shortstack[r]{0.05890\\{}$[0.0348,0.0885]$} \\
\bottomrule
\end{tabular*}
\end{table}

\subsection{How do the single-factor models compare?}
In improvised speech the level-only gain is 0.302, about 89\% of the full model's 0.340 (Table~\ref{tab:ablation}). In scripted speech the corresponding gains are 0.204 and 0.206. Each model has its own reference chain, so the single-factor gains need not sum to the full gain.

Adding level to switching in improvised speech raises the matched gain by 0.245 [0.177, 0.317] and the adjacent gain by 0.071. Adding switching to level raises them by 0.038 [0.001, 0.078] and 0.015. In debates the rule assigns 0.070--0.077 to level and 0.923--0.930 to switching. The switching-only and full gains are 0.05887 and 0.05890. Adding switching to level raises the matched gain by 0.05871 and lowers the adjacent gain by 0.04735.

\begin{table}[!t]
\centering\footnotesize
\caption{Joint NLL at twelve positions for decoders trained on two. Bold marks the lowest point estimate in each column. The first two columns are the IEMOCAP genres.}\label{tab:systems}
\setlength{\tabcolsep}{2.5pt}
\begin{tabular*}{\columnwidth}{@{\extracolsep{\fill}}lrrrr@{}}
\toprule
Model & Improv. & Scripted & Dutch & Debate\\
\midrule
Linear CRF & 12.1983 & 12.4495 & 6.7657 & 3.1196 \\
BiGRU-CRF & 12.2519 & 12.7069 & 7.4886 & 3.7811 \\
Window bridge & 12.0732 & 12.3038 & 6.7342 & \textbf{3.0168} \\
Refitted local & 11.8876 & 12.1383 & 6.7176 & 3.1258 \\
Trend suppressed & 11.7628 & 12.1853 & 6.7742 & 3.1538 \\
Base & 11.7643 & 12.1887 & 6.7741 & 3.1538 \\
Projection & 11.6709 & 12.1360 & 6.7344 & 3.2009 \\
Coupled & \textbf{11.3309} & \textbf{11.9298} & \textbf{6.5761} & 3.1421 \\
\bottomrule
\end{tabular*}
\end{table}

\subsection{Whole-system comparisons}
The complete system achieves lower joint NLL and lower mean RPS than the short-window BiGRU-CRF across all 16 combinations of evaluation set and gap length (Supplementary Table S1). Pointwise 95\% intervals for the differences have positive lower limits in all 16 settings for joint NLL and in 14 for RPS. These comparisons include the ordinal features and the coupling.

Across both speech genres, the coupled model has the lowest joint NLL among the short-window systems at each extrapolation length. At twelve ratings it improves on the refitted local model by 0.557 [0.399, 0.734] in improvised speech and 0.208 [0.102, 0.314] in scripted speech. The reductions over the linear CRF are 0.867 and 0.520, and over the BiGRU-CRF 0.921 and 0.777. The Dutch estimate against the linear CRF is 0.190 [$-0.261$, 0.701]. In debates the window bridge achieves the lowest loss, with a difference of $-0.125$ [$-0.212$, $-0.029$] relative to the coupled system (Table~\ref{tab:systems}).

A BiGRU-CRF trained directly on eight missing ratings scores 7.774 in improvised and 7.992 in scripted speech. The two-rating decoder with coupling scores 7.684 and 7.907. Differences favor coupling in four of five sessions in each genre, averaging 0.090 [$-0.002$, 0.184] and 0.085 [$-0.013$, 0.177]. Direct training uses 351--403 long paths per fold, compared with 1,159--1,319 short paths.

\subsection{What the base contributes}
The integrated field improves mean RPS over the refitted local model at every length in both speech genres. At twelve positions the reductions are 0.00385 [0.00205, 0.00590] in improvised dialogue and 0.00143 [0.00022, 0.00268] in scripted dialogue. The reductions at positions four through nine reach 0.00452 and 0.00246. Coupling retains these predictions to a maximum RPS difference of $1.12\times10^{-14}$.

The original primary test of the base decoder compared integration with local refitting. It gives a joint gain of 0.123 [$-0.009$, 0.267] in improvised speech at twelve ratings. In scripted speech the difference is $-0.050$ [$-0.145$, 0.044]. At eight ratings both estimates favor integration, by 0.086 [0.027, 0.144] and 0.069 [0.003, 0.136]. The joint advantage of coupling in scripted speech therefore extends to a setting where integration alone improves the marginal score but loses ground on path probability.

\section{Discussion}
\subsection{Duration and recurrence}
Suppose a researcher wants to know how often an observer would report sustained high arousal. A pair-matched chain and the coupled law agree on expected time above threshold and the expected number of threshold crossings. They can still assign different probabilities to an uninterrupted high episode. More generally, $M_r$ and $Q$ agree on the expected count of every pattern spanning at most $r+1$ consecutive positions. Each count is a sum of indicators of matched blocks. The probability of at least one occurrence may depend on how those indicators overlap throughout the gap.

Expected time above threshold follows directly from site probabilities. Assessing recurrence requires the joint law and a choice of threshold. The projection profile shows which differences in path score survive after fixing the shorter patterns.

\subsection{A shared tendency within an interval}
High ratings favor high-level components. Repeated changes inform the switching component even when they alternate in direction. Within one gap, level shifts may reflect the speaker, an observer's use of the scale or cues omitted from the signal representation.

\subsection{When adjacent structure dominates}
In K-EmoCon, 2,910 of 19,760 five-second edges lack usable sensor evidence at $g=12$. The corresponding counts are 58 of 3,926 in improvised speech and four of 4,628 in scripted speech. Modality, timing, signal quality and persistence vary together. The loss in moving from the base to the projected chain motivates preserving base pair probabilities when introducing longer memory in persistent sequences.

\section{Conclusion}
In improvised dialogue, the coupled law improves path probability in every session even after matching all adjacent pairs. More than half of the mean gain persists after matching every consecutive triple. The projection family measures the value of increasingly long rating histories while keeping individual forecasts fixed. In debates, the decomposition explains how changes in adjacent probabilities offset gains from longer histories.

\appendices
\section{Base decoder}\label{app:base}
\subsection{Complete ordinal feature map}
All features below are summed over their indicated edges or interior sites. Let $x,y$ denote consecutive centered ratings, $d=y-x$, $J=\mathbf{1}\{d\ne 0\}$, and $f_i=r_{i,0}$. Write $\bar h$ for the mean of $h_i$ across all edges. For a sequence $z$, write $z_t^+=z_t+z_{t+1}$ and $z_t^-=z_t-z_{t+1}$. On edge $i$ we use the following ten features, with edge subscripts suppressed.

\begin{equation}
\begin{gathered}
\log T_{xy},\quad J,\quad |d|,\quad d^2/2,\quad hJ,\quad s\,\mathrm{sign}(d),\\
h|d|,\quad sd,\quad fJ,\quad f|d|.
\end{gathered}
\end{equation}
For a site $t$ with candidate level $y$, the fourteen site features other than the separate slope interaction are

\begin{equation}
y^2,\quad \rho_g y(a+b)/2,\quad y,\quad yh_t^+,\quad yh_t^-,\quad ys_t^+,\quad y^2h_t^+/2,
\end{equation}
\begin{equation}
\rho_g|y-a|,\quad \rho_g|y-b|,\quad yU_t,\quad y\bar{h},\quad yf_t^+,\quad yf_t^-,\quad y^2f_t^+/2.
\end{equation}
For the remaining ten features, normalize each of the threshold contrasts $(-3,-1,1,3)$, $(1,-1,-1,1)$, and $(-1,3,-3,1)$ to unit Euclidean norm. Let $\phi(-2)=0$ and define the four successive increments of $\phi$ by a normalized contrast. With $C=\phi(y)-\phi(x)$, include $sC$ and $h\,\mathrm{sign}(d)C$ per edge for all three contrasts. For the last two add $\phi(y)$ and $\phi(y)h_t^+$ at each interior site. Each of the resulting 35 statistics, including the slope term, has a separate coefficient.

\subsection{Fitting and inference}
We obtain $T$ by adding one to each transition count and normalizing rows. The direction prior uses empirical sign frequencies. The objective adds $0.0005\|\omega-e_1\|^2$ to weighted mean NLL, where $e_1$ places unit weight on the log transition prior and zero elsewhere. We initialize at $e_1$ and use BFGS with analytic gradients. Removing the integral leaves 34 coefficients.

For numerical inference, collect edge and right-site contributions into $R_i(x,y)$, with no site contribution on the last edge. Starting with unit mass on the left anchor gives the recursion

\begin{equation}
\begin{gathered}
A_0(x)=\mathbf{1}\{x=a\},\\
A_i(y)=\sum_{x\in\mathcal{Y}}A_{i-1}(x)\exp R_i(x,y),\qquad Z=A_m(b).
\end{gathered}
\end{equation}
We implement this recurrence in log space. The backward recursion starts at the right anchor. Multiplying forward and backward messages and dividing by $Z$ yields the marginal at each hidden site. We checked the recursion against exhaustive summation at two and four positions. The maximum absolute discrepancy was below $4\times 10^{-15}$. Replacing withheld labels left predictions unchanged.

\section{Implementation and access}\label{app:details}
\subsection{Edge estimators and comparators}
\textbf{IEMOCAP.} We use frozen all-MiniLM-L6-v2 text \cite{r24}, WavLM Base speech \cite{r25}, and CLIP ViT-B/32 video representations \cite{r26}. We use the existing simulated occlusion condition, masking the lower region of the left video panel. Four frames are sampled at the midpoints of equal-duration quarters. We reduce the text, speech, and two panel embedding blocks separately to 32 principal components each on training utterances. Five acoustic summaries capture log RMS, pitch median and interquartile range, voiced fraction, and word rate. Nine video statistics summarize movement in three regions.

Each of the 142 resulting utterance features contributes two values, their difference, and its absolute value. Two durations and the time gap give $4\times142+3=571$ inputs. We standardize within training folds and divide each block by the square root of its nonconstant dimension. Linear scores for movement and direction use the half-sum and half-difference of forward and reversed designs, respectively. Only movement has an intercept. In flat, down, up order, the scores multiply $(-2,1,1)/\sqrt{6}$ and $(0,-1,1)/\sqrt{2}$. A softmax fits the fractions of annotator votes by cross-entropy with unit ridge regularization.

\textbf{EmoWOZ-CS.} We use within-word character TF--IDF features of lengths three through five, sublinear term frequency, minimum document frequency three, and a vocabulary capped at 30,000. We concatenate both messages with their signed and absolute differences. A multinomial logistic regression fits the direction vote distribution. Participant folds use a shuffled list with seed 20261215, allocated round-robin.

\textbf{K-EmoCon.} Each five-second E4 window supplies blood volume pulse, electrodermal activity, temperature, acceleration magnitude, and the norm of the acceleration difference. Each channel contributes its mean, standard deviation, 10th, 50th and 90th percentiles, end-to-start change, and mean absolute successive difference. We require at least 90\% of nominal samples per stream after deduplication. Two 35-dimensional descriptors and their difference yield 105 features. A multinomial regression uses standardized features and vote fractions. Both logistic estimators use inverse regularization strength one.

\subsection{Training and numerical details}
\textbf{Recurrent comparator.} At each site the input contains the two incident seven-dimensional edge vectors, two one-hot endpoint codes, an interior indicator, and relative position. Each edge contains three log probabilities, three log likelihood ratios, and a validity flag. One bidirectional layer has 32 units per direction. A linear projection produces five site scores, and an edge projection produces 25 transition scores. We use AdamW for 30 epochs, learning rate 0.002, weight decay 0.001, weighted sampling with replacement, batches of 128, and gradient clipping at one. The three seeds are 17, 29, and 43. We use seed 20261216 for paired resampling.

\textbf{Direct training.} The eight-position recurrent model uses the same optimizer and seeds, with 120 updates per seed in folds 1--2 and 90 in folds 3--5.

\textbf{Evaluation cost.} The three corpora yield $5+5+16=26$ training folds. Each IEMOCAP fit scores two genres. Thus each length yields $5+5+5+16=31$ evaluation tables. Across four lengths the 124 tables contain 25,162 path entries. With cached inputs, the base, coupling, projection and single-factor evaluations took 6.31 seconds on an ARM64 Mac.

\subsection{Numerical verification and availability}
Batch maxima for the full mixture ranged from 24 to 504 scaling sweeps (median 88). At twelve ratings the medians were 28 in each speech genre, 52 in Dutch dialogue and 456 in debates. All debate batches converged. At this length $Q$ and $M$ agreed on debate pair probabilities to within $4.4\times10^{-14}$. The adjacent loss in Table~\ref{tab:main} measures the change from $P$ to $M$.

We use double precision and log-space normalization. Forward propagation after row normalization supplies the projection tables. At two and four ratings the mixture mass, margins, adjacent tables and observed log probabilities agree with enumeration to within $2\times10^{-15}$. At eight and twelve ratings, sequential component updates and direct summation agree on log probabilities to within $1.42\times10^{-14}$. Setting both tilts to zero recovers base NLL to within $1.27\times10^{-12}$.

Supplementary Table~S1 reports aggregate comparisons across gap lengths. Reproducing upstream signals requires the corpus releases.

\section*{Acknowledgment}
The authors used OpenAI ChatGPT and Codex~\cite{ai} to assist with drafting and editing the manuscript, preparing figures and tables, and writing analysis and verification code. This assistance applies throughout the article and its supplementary materials.

\clearpage
\onecolumn
\setlength{\parindent}{0pt}
\setlength{\parskip}{5pt}

\begin{center}
{\Large\bfseries Marginal-Preserving Latent Coupling for\\[3pt] Reconstructing Arousal Trajectories}\\[10pt]
{\large Supplementary results}
\end{center}
\medskip
{\large\bfseries Table S1. Whole-system comparisons across gap lengths}

We trained both path decoders on gaps of two ratings. Both systems receive the same anchors and edge information at evaluation. The comparator is the three-seed BiGRU-CRF with short-window supervision. Section 7 reports the separate comparison with a recurrent model trained on eight hidden ratings.

\begin{center}
\footnotesize
\setlength{\tabcolsep}{3pt}
\renewcommand{\arraystretch}{1.55}
\begin{tabular*}{\linewidth}{@{\extracolsep{\fill}}lrrrrrrrr@{}}
\toprule
& & &\multicolumn{2}{c}{Joint NLL}&\multicolumn{2}{c}{Reduction in joint NLL}&\multicolumn{2}{c}{Reduction in mean RPS}\\
\cmidrule(lr){4-5}\cmidrule(lr){6-7}\cmidrule(l){8-9}
Setting & Gap & Paths & BiGRU-CRF & Coupled & Estimate & 95\% interval & Estimate & 95\% interval\\
\midrule
Improvised & 2 & 1543 & 1.9700 & 1.9197 & 0.0504 & $[0.0267,0.0759]$ & 0.00170 & $[0.00070,0.00274]$ \\
Improvised & 4 & 925 & 4.0400 & 3.8319 & 0.2081 & $[0.1609,0.2576]$ & 0.00357 & $[0.00244,0.00473]$ \\
Improvised & 8 & 471 & 8.2079 & 7.6841 & 0.5238 & $[0.4009,0.6518]$ & 0.00543 & $[0.00351,0.00742]$ \\
Improvised & 12 & 302 & 12.2519 & 11.3309 & 0.9209 & $[0.7046,1.1538]$ & 0.00727 & $[0.00473,0.00988]$ \\
Scripted & 2 & 1762 & 2.0585 & 1.9987 & 0.0598 & $[0.0308,0.0888]$ & 0.00156 & $[0.00002,0.00296]$ \\
Scripted & 4 & 1032 & 4.1175 & 3.9549 & 0.1626 & $[0.1107,0.2160]$ & 0.00331 & $[0.00208,0.00455]$ \\
Scripted & 8 & 532 & 8.3232 & 7.9071 & 0.4161 & $[0.2867,0.5462]$ & 0.00590 & $[0.00404,0.00782]$ \\
Scripted & 12 & 356 & 12.7069 & 11.9298 & 0.7771 & $[0.5599,1.0069]$ & 0.00804 & $[0.00576,0.01025]$ \\
EmoWOZ-CS & 2 & 2507 & 0.7013 & 0.6764 & 0.0250 & $[0.0061,0.0440]$ & 0.00073 & $[-0.00008,0.00153]$ \\
EmoWOZ-CS & 4 & 991 & 1.7317 & 1.5803 & 0.1514 & $[0.0960,0.2082]$ & 0.00281 & $[0.00142,0.00416]$ \\
EmoWOZ-CS & 8 & 167 & 4.4650 & 3.9825 & 0.4825 & $[0.2349,0.7589]$ & 0.00796 & $[0.00368,0.01279]$ \\
EmoWOZ-CS & 12 & 44 & 7.4886 & 6.5761 & 0.9125 & $[0.1318,1.9436]$ & 0.00412 & $[-0.00532,0.01310]$ \\
K-EmoCon & 2 & 6765 & 0.3655 & 0.3558 & 0.0097 & $[0.0026,0.0185]$ & 0.00040 & $[0.00016,0.00069]$ \\
K-EmoCon & 4 & 4035 & 0.8710 & 0.8398 & 0.0312 & $[0.0087,0.0589]$ & 0.00107 & $[0.00038,0.00191]$ \\
K-EmoCon & 8 & 2210 & 2.1812 & 1.9340 & 0.2472 & $[0.1250,0.3974]$ & 0.01098 & $[0.00622,0.01655]$ \\
K-EmoCon & 12 & 1520 & 3.7811 & 3.1421 & 0.6390 & $[0.3864,0.9315]$ & 0.02980 & $[0.02234,0.03731]$ \\
\bottomrule
\end{tabular*}
\end{center}

\textbf{Reading the estimates.} Each reduction equals comparator loss minus coupled loss, computed before rounding. Positive values favor the coupled system. Joint negative log likelihood (NLL) is in nats per path. Mean ranked probability score (RPS) averages the normalized ordinal score over hidden positions. The coupled law preserves the base decoder's single-position distributions, so differences in RPS reflect the base forecasts.

\textbf{Sampling.} The table uses full estimates including development folds. Intervals are pointwise paired percentile intervals from 10,000 cluster resamples. The two IEMOCAP genres share parameters learned on improvised training dialogue. Resampling draws dialogues within fixed sessions in IEMOCAP, participants in EmoWOZ-CS and debates in K-EmoCon. The lengths reuse conversations and differ in eligibility.

\textbf{Relation to the primary comparison.} This table compares complete systems. Table 2 in the article holds the coupled model's adjacent probabilities fixed. Table 3 repeats that comparison with a separate matched projection for each factor configuration. Figure 4 fixes the twelve-rating paths and varies the length of the matched blocks.

\textbf{Source.} The estimates were calculated from the archived performance and contrast tables.
\end{document}